\documentclass{article}
\usepackage{microtype}
\usepackage{graphicx}
\usepackage{booktabs}
\usepackage{hyperref}

\usepackage[preprint]{icml2027}
\usepackage{iftex}
\ifXeTeX
\usepackage{fontspec}
\IfFontExistsTF{TeX Gyre Termes}{\setmainfont{TeX Gyre Termes}}{\IfFontExistsTF{Times New Roman}{\setmainfont{Times New Roman}}{}}
\fi
\usepackage{amsmath,amssymb}
\usepackage{algorithm,algorithmic}
\usepackage{xcolor,colortbl,multirow,array}
\usepackage{xurl,balance}
\definecolor{tint}{HTML}{E7F3F1}
\definecolor{muted}{HTML}{485A68}
\definecolor{group}{HTML}{163B54}
\newcommand{\metricup}{\ensuremath{\,\uparrow}}
\newcommand{\mc}[1]{\textcolor{group}{\textbf{#1}}}
\definecolor{deep}{HTML}{126856}
\newcommand{\RMS}{\operatorname{RMS}}
\newcommand{\clip}{\operatorname{clip}}
\newcommand{\norm}[1]{\left\lVert #1\right\rVert}
\newcommand{\lp}{L$^2$P}
\icmltitlerunning{Diffusion Caching with Direct Displacement Calibration}
\begin{document}
\twocolumn[
\icmltitle{Diffusion Caching with Direct Displacement Calibration}
\begin{center}
\textbf{Mingyu Liang}\qquad\textbf{Dingkun Xu}\\
Nanjing University
\end{center}
\vskip 0.12in
]
\makeatletter
\global\icml@noticeprintedtrue
\makeatother
\hypersetup{pdfsubject={Author preprint},pdfauthor={Mingyu Liang, Dingkun Xu},pdftitle={Diffusion Caching with Direct Displacement Calibration}}
{\let\thefootnote\relax\footnotetext{Preprint.}}
\raggedbottom
\begin{abstract}
A cache can reproduce the full sampler's displacement exactly and still miss its next state. Any gap at the start survives the jump. We propose \emph{direct displacement calibration} (DDC). Using 24 trajectory pairs per grid, we fit one coefficient per multi-step jump to approximate the displacement from the recorded sparse state to the next full-sampling state. At fixed student states on two Qwen-Image grids, fitting the teacher's displacement reproduces its motion more accurately in all 12 held-out scene--grid comparisons. Yet DDC lands closer to the teacher in all 12. With 11 or 12 model evaluations, DDC speeds up online generation by $2.65$--$4.06\times$ over full sampling. Across three benchmarks, DDC retains 317 of 399 full-sampling text matches under blind transcription, compared with 256 for the strongest of three caches selected by retention in each setting.
\end{abstract}

\section{Introduction}
All five samplers in Figure~\ref{fig:examples} produce a recognizable bookstore. Full sampling and DDC spell \emph{CHAPTER ONE BOOKS} correctly. TeaCache distorts both \emph{O}s in \emph{BOOKS}, and \lp{} adds a third. How much correct text survives acceleration?

Diffusion caches reuse or predict intermediate computations~\citep{tea,taylor,l2p}. Suppose the model runs at step 7 and next at step 10. We call these steps \emph{anchors}. Copying the full sampler's displacement exactly preserves any gap at step 7. How should a cache compensate for this gap?

\noindent\begin{minipage}{\columnwidth}
\centering
\includegraphics[width=\linewidth]{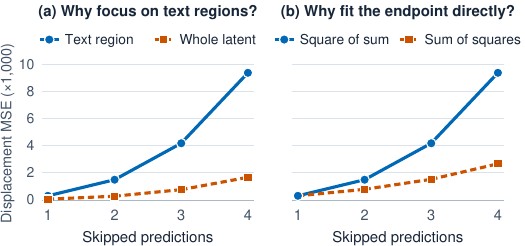}
\makeatletter\def\@captype{figure}\makeatother
\caption{\textbf{Extrapolation over skipped steps.} (a) Mean squared displacement error in text regions and across the latent grid. (b) Squaring the accumulated error versus summing squared contributions in text regions. We use 24 Qwen-Image trajectories without noise injection or time adjustment.}
\label{fig:motivation}
\end{minipage}
\newcommand{\img}[2]{\includegraphics[width=.192\textwidth]{figures/#1-#2.png}}
\newcommand{\detail}[3]{\includegraphics[viewport=#3,clip,width=.192\textwidth]{figures/#1-#2.png}}
\newcommand{\images}[1]{\img{#1}{Native}&\img{#1}{TaylorSeer}&\img{#1}{TeaCache}&\img{#1}{L2P}&\img{#1}{E}}
\newcommand{\details}[3]{\detail{#1}{Native}{#2}&\detail{#1}{TaylorSeer}{#3}&\detail{#1}{TeaCache}{#2}&\detail{#1}{L2P}{#2}&\detail{#1}{E}{#2}}
\newcommand{\methods}{\textbf{Native}&\textbf{TaylorSeer}&\textbf{TeaCache}&\textbf{L}$^{\mathbf 2}$\textbf{P}&\textcolor{deep}{\textbf{Ours}}}
\begin{figure*}[!t]
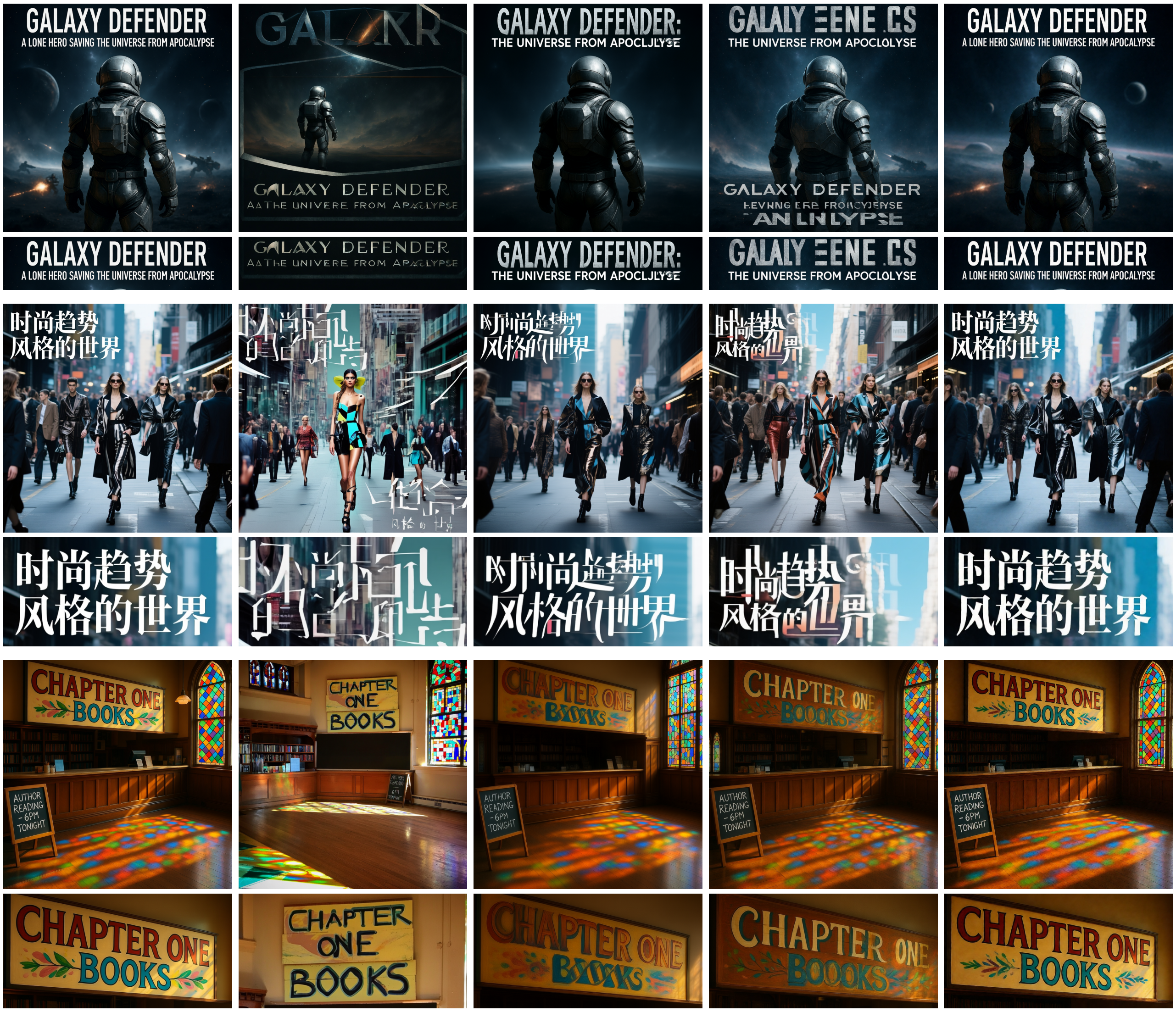

\centering
\setlength{\tabcolsep}{1.4pt}
\small
\begin{tabular}{@{}ccccc@{}}
\methods\\[2pt]
\images{oneig-en-047}\\[-1pt]
\details{oneig-en-047}{0 788 1024 1024}{0 0 1024 236}\\[3pt]
\images{oneig-zh-058}\\[-1pt]
\details{oneig-zh-058}{0 748 580 1024}{0 748 580 1024}\\[3pt]
\images{oneig-en-139}\\[-1pt]
\details{oneig-en-139}{88 678 768 1018}{286 687 846 967}
\end{tabular}
\caption{\textbf{OneIG on the 30-step Qwen-Image grid.} Crops show a subtitle, a Chinese headline and a bookstore sign. Astra reads \emph{CHAPTER ONE BOOKS} correctly in both Native and DDC, but marks extra unreadable text in Native. Only DDC matches the entire bookstore reference.}
\label{fig:examples}
\end{figure*}

Each skipped step contributes its velocity error weighted by the step size~\citep{flow}. On the 30-step grid, we extrapolated at unit strength over the four skipped steps in each of $14\to19$ and $19\to24$ (Figure~\ref{fig:motivation}). Weighting latent cells by overlap with reviewed text polygons in full-sampling images gave $5.61$ times the full-grid mean squared displacement error. In text regions, squaring the accumulated error gave $3.52$ times the sum of squared contributions.

Full sampling (teacher) and sparse sampling (student) use the same frozen model. For $7\to10$ on the 30-step grid, velocities at steps 5 and 7 fix a correction direction. Fitting the teacher's displacement gives a coefficient of zero after clipping. Starting the target displacement at the recorded student state instead gives $0.168$.

\emph{Direct displacement calibration} (DDC) uses this second target. The projection of the starting gap onto the correction direction determines how the coefficient changes. At inference, the student applies it in one update using only its own velocities.

We select anchors on full trajectories and record sparse trajectories with the same noise and time rules used at inference. These rules shape the starting state of each jump. We fit each interval independently on the recorded pairs.

On three text rendering benchmarks and two Qwen-Image grids~\citep{qwen}, we track which full-sampling matches survive acceleration and which prompts become newly correct.

\section{Related Work}
\paragraph{Choosing evaluation times.}
Align Your Steps optimizes sampling schedules~\citep{ays}. BudCache searches for a cache policy at a fixed budget~\citep{budcache}. MeanCache assigns a cost to each interval using the error in average velocity~\citep{meancache}. DDC tracks changes in the teacher's clean image estimate while limiting a penalty on endpoint errors.

\paragraph{Predicting the next state.}
TeaCache uses changes in time-conditioned features to decide when to reuse a trunk residual~\citep{tea}. TaylorSeer extrapolates features~\citep{taylor} and \lp{} fits linear weights to predict features at individual steps~\citep{l2p}. We apply both predictors to model outputs. LEAP predicts outputs from past evaluations~\citep{leap}. D3-Cache uses dynamic mode decomposition to forecast velocities~\citep{d3cache}.

MeanCache estimates average velocity from cached Jacobian--vector products~\citep{meancache}. Multiplying by the signed interval length gives a displacement. We study how its target depends on the starting state.

S4S fits solver coefficients to a teacher's final output~\citep{s4s}. PAS fits PCA coordinates sequentially to match intermediate states~\citep{pas}. DDC fixes a direction from two velocities and fits one scalar per jump on recorded student trajectories.

\paragraph{Preparing the next evaluation.}
Restart revisits noisier states~\citep{restart}. AMO uses attention to vary overshooting across image regions~\citep{amo}. GuideCache recomputes both guidance branches for selected tokens~\citep{guidecache}. In DDC, attention controls one part of the noise after a jump. The realized perturbation sets the next time input and affects the starting state recorded for the next fit.

\begin{figure*}[t]
\centering
\includegraphics[width=\textwidth]{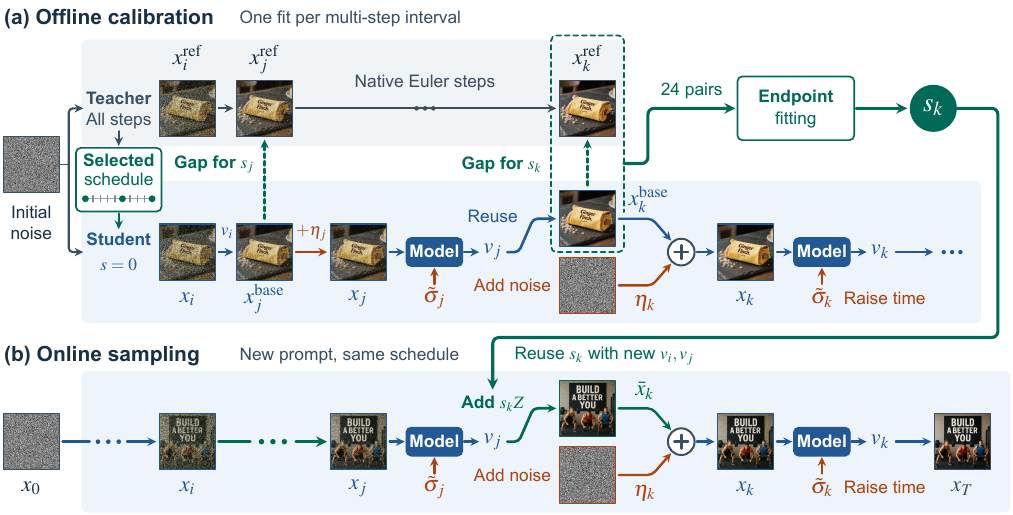}
\caption{\textbf{From one anchor to the next.} (a) Full trajectories determine the anchors. At each jump, we record the gap $Y$ between the student's reuse estimate and the teacher endpoint before adding noise. We fit $s_k Z$ to this gap across 24 pairs. (b) At inference, the student adds $s_k Z$ to reach $\bar x_k$. In both stages, noise and a time adjustment prepare the next evaluation after an interior multi-step jump.}
\label{fig:recipe}
\end{figure*}

\section{Method}
\label{sec:method}
At anchor $j$ the model predicts a velocity $v_j=v_\theta(x_j,\widetilde{\sigma}_j)$ from the current state and model time~\citep{flow}. Figure~\ref{fig:recipe} distinguishes the landing point $\bar x_k$ that we calibrate from the input $x_k$ to the next evaluation. A perturbation can separate these two states.

\paragraph{Error at the next anchor.}\label{sec:target}
For a jump $j\to k$, let $x_j$ be the student state and $x_j^{\mathrm{ref}}$ the teacher state. The teacher takes $k-j$ Euler steps, each updating $x_{t+1}^{\mathrm{ref}}=x_t^{\mathrm{ref}}+h_tv_t^{\mathrm{ref}}$. The student must cover $x_k^{\mathrm{ref}}-x_j$ in a single jump.

On the native grid $\sigma_0>\cdots>\sigma_T$, let $h_t=\sigma_{t+1}-\sigma_t$ and $\Delta\sigma_{jk}=\sigma_k-\sigma_j$. Reusing $v_j$ gives a first estimate $x_k^{\rm base}$. Its gap $Y_{jk}$ to the teacher splits into two terms,
\begin{equation}
\begin{aligned}
 x_k^{\rm base} &= x_j+\Delta\sigma_{jk}v_j,\\
 Y_{jk} &= x_k^{\mathrm{ref}}-x_k^{\rm base} \\
 &=\underbrace{x_k^{\mathrm{ref}}-x_j^{\mathrm{ref}}-\Delta\sigma_{jk}v_j}_{\text{local displacement error}}
  +\underbrace{x_j^{\mathrm{ref}}-x_j}_{\text{incoming offset}} .
\end{aligned}
\label{eq:label}
\end{equation}
The schedule fixes the interval and its teacher endpoint. The previous jump determines $x_j$ and influences $v_j$. Even if the first term vanishes, the incoming offset remains. DDC fits the sum of both terms.

\subsection{Selecting anchors on the full trajectory}
\label{sec:anchors}
Each grid uses the same 24 calibration prompts, covering six scenes, two languages and two text lengths. The prompts are disjoint from evaluation. For each prompt, teacher and student share the frozen model and initial noise. We select $K$ evaluation steps starting at step 0.

A long jump can miss the teacher endpoint or skip changes in the teacher's clean image estimate. We measure both effects for each candidate interval. Given teacher velocity $v_t^{\mathrm{ref}}=v_\theta(x_t^{\mathrm{ref}},\sigma_t)$ and clean image estimate $u_t=x_t^{\mathrm{ref}}-\sigma_t v_t^{\mathrm{ref}}$, we compute
\begin{align}
 e_{jk}&=\norm{x_j^{\mathrm{ref}}+\Delta\sigma_{jk}v_j^{\mathrm{ref}}-x_k^{\mathrm{ref}}}_{\rm rms}^{2}, \nonumber\\
 d_{jk}&=\sum_{j<t<k}\norm{u_t-u_j}_{\rm rms}^{2},
 \label{eq:costs}
\end{align}
where $\norm{\cdot}_{\rm rms}^2$ is the mean of the squared entries. The first cost measures the error of a single Euler jump. The second measures how far intermediate estimates move from $u_j$.

We normalize each cost by its total on a reference schedule and average over prompts. Dynamic programming minimizes the sum of normalized $d_{jk}$ subject to the reference schedule's penalty budget for large endpoint errors (Appendix~\ref{app:grid}). All prompts on this model and grid share the resulting anchors.

\subsection{Fitting the displacement from the student state}
\label{sec:fit}
\paragraph{A correction from two velocities.}
Let $D_j$ be the slope of velocity between anchors $i<j$ on the native grid. Linear extrapolation predicts a change of $(\sigma_t-\sigma_j)D_j$ at step $t$. Summing these changes with their Euler step sizes gives the candidate correction
\begin{equation}
 Z_{jk}=
 \underbrace{\Big[\sum_{t=j}^{k-1}h_t(\sigma_t-\sigma_j)\Big]}_{\text{grid weight }\kappa_{jk}}\,
 \underbrace{\frac{v_j-v_i}{\sigma_j-\sigma_i}}_{\text{velocity slope }D_j}.
 \label{eq:feature}
\end{equation}
We precompute $\kappa_{jk}$ for each interval. For $7\to10$ on the 30-step grid, the student uses velocities at steps 5 and 7 with the combined weight of steps 8 and 9. A single step has zero weight and uses Euler.

\paragraph{Fitting one coefficient per interval.}
We scale $Z_{jk}$ by $s\in[0,1]$. The endpoints $s=0$ and $s=1$ correspond to velocity reuse and full linear extrapolation. The inner product of $Z_{jk}$ and $Y_{jk}$ measures how closely the proposed correction aligns with the one the student needs.

For a given interval, write $Y_q$ and $Z_q$ for the target and candidate on calibration prompt $q$. We fit a common coefficient across 24 trajectory pairs, weighting each latent entry equally. Let $U=\sum_q\langle Z_q,Y_q\rangle$ and $V=\sum_q\norm{Z_q}^2$.

For $V>0$, the fitted coefficient is
\begin{align}
 s_k&=\arg\min_{0\le s\le1}
 \Big[\sum_q\norm{Y_q-sZ_q}^2+0.01V(s-1)^2\Big]\nonumber\\
 &=\clip_{[0,1]}\!\left(\frac{U+0.01V}{1.01V}\right).
 \label{eq:gain}
\end{align}
If $V=0$, every candidate correction is zero and we set $s_k=0$.

\paragraph{How the starting state changes the fit.}
Let $b_q=x_{j,q}^{\mathrm{ref}}-x_{j,q}$ be the incoming offset. With the same $Z_q$, we fit either the first term of Eq.~\eqref{eq:label} (Local-only) or both terms (Endpoint). For $V>0$, subtracting the two solutions in Eq.~\eqref{eq:gain} before clipping gives
\[
 s_{\mathrm{Endpoint}}^*-s_{\mathrm{Local}}^*
 =\frac{\sum_q\langle Z_q,b_q\rangle}{1.01V}.
\]
Only the projection along $Z_q$ contributes to this difference. On the first multi-step jump the states coincide and the fits agree. On the next jumps, the offset can move one solution inside the admissible range while the other remains at a bound after clipping.

\paragraph{The same comparison in velocity units.}
For $\Delta\sigma_{jk}\ne0$, let $\bar v^{\mathrm{ref}}_{jk}$ be the teacher displacement divided by $\Delta\sigma_{jk}$. To reach the teacher endpoint from $x_j$, the student needs
\[
  \frac{x_k^{\mathrm{ref}}-x_j}{\Delta\sigma_{jk}}
  =\bar v^{\mathrm{ref}}_{jk}
   +\frac{x_j^{\mathrm{ref}}-x_j}{\Delta\sigma_{jk}} .
\]
The second term vanishes when the starts agree. Even with different starts, the two fits agree before clipping if $\sum_q\langle Z_q,b_q\rangle=0$.

We additionally compare with Stepwise, which fits the teacher velocities at the skipped steps. The three targets use the same extrapolation direction and coefficient bounds.

\newpage
\paragraph{One update at inference.}
On a new prompt, we compute $Z_{jk}$ from the cached $v_i$ and current $v_j$ and reuse the stored coefficient $s_k$ for one update,
\begin{equation}
 \bar x_k=x_k^{\rm base}+s_kZ_{jk}=x_j+\Delta\sigma_{jk}v_j+s_kZ_{jk}.
 \label{eq:write}
\end{equation}
The update requires no intermediate model calls. We index $s_k$ by the destination of the jump.

\subsection{Preparing the next state and time input}
\label{sec:student}
We calibrate the landing point $\bar x_k$ before adding noise. We then feed the perturbed state $x_k$ and adjusted time to the model. The next jump starts at $x_k$ with the resulting velocity $v_k$.

Collection and inference share the same perturbation and time rules. We record one student trajectory per prompt with $s=0$. At inference, the fitted corrections change the states the student visits. The teacher uses the native grid without added noise.

\paragraph{Perturbing the next starting state.}
Figure~\ref{fig:motivation} shows larger extrapolation errors in text regions. We add global noise and a second noise field weighted by text attention after each nonterminal multi-step jump ($k-j>1$, $k<T$).

During collection, $\bar x_k=x_k^{\rm base}$. At inference we use Eq.~\eqref{eq:write}. Let $r$ be the root mean square (RMS) of the displacement $\bar x_k-x_j$, and $r_M$ its RMS weighted by the attention mask $M$ for the requested text (Appendix~\ref{sec:noise}). With independent standard Gaussian fields $\epsilon_g$ and $\epsilon_t$, we set
\begin{align}
 \eta_k &= 0.20\,r\epsilon_g+0.10\,r_M M\odot\epsilon_t, \nonumber\\
 x_k &= \bar x_k+\eta_k. \label{eq:noise}
\end{align}
Only the second term requires a text span. With no span or an empty mask, $r_M=0$. The sampler keeps the same anchors and fitted coefficients, applies global noise and adjusts the next time input using that noise.

\paragraph{Adjusting the next time input.}
We use the RMS of the realized perturbation after rounding as an empirical increment to the next time input, capped at 1,
\begin{equation}
 \widetilde{\sigma}_k=\min(1,\sigma_k+\RMS(x_k-\bar x_k)).
 \label{eq:lift}
\end{equation}
Only the next call $v_k=v_\theta(x_k,\widetilde{\sigma}_k)$ uses this time. The integration step, slope and weight still use the native grid. Single steps and the final output receive neither noise nor a time shift.

\paragraph{Recording the calibration pair.}
For $j\to k$, we record $Y_{jk}$ and $Z_{jk}$ before adding noise at $k$. The perturbation at $k$ first enters the fit for the \emph{following} jump, through its starting state $x_k$ and velocity $v_k$.

\section{Experiments}
\label{sec:exp}
We compare DDC with existing caches and low-step Euler sampling. Section~\ref{sec:ablation} tests fitting targets and sampler components.

\begin{table*}[t]
\caption{\textbf{Text rendering and visual preference.} Native is the full-sampling reference. Bold marks the best accelerated method per column and dataset. F1 measures token overlap and CR measures exact matches.}
\label{tab:main}
\centering\footnotesize
\begingroup
\setlength{\tabcolsep}{2pt}
\renewcommand{\arraystretch}{1.15}
\newcommand{\blocktitle}[2]{\multirow{5}{*}{\shortstack[l]{\mc{#1}\\[3pt]#2}}}
\newcommand{\numberhead}{QJ\metricup & HPSv3\metricup & F1\metricup & CR\metricup}
\begin{tabular*}{\textwidth}{@{\extracolsep{\fill}}llrrrr@{\hspace{8pt}}rrrr@{}}
\toprule
 & & \multicolumn{4}{c}{\textbf{30-step grid}} & \multicolumn{4}{c}{\textbf{50-step grid}}\\
\cmidrule(lr){3-6}\cmidrule(lr){7-10}
Dataset & Method & \numberhead & \numberhead \\
\midrule
\blocktitle{Qwen-Image}{P198} & Native & 45.68 & 10.78 & 71.47 & 25.49 & 42.38 & 10.82 & 71.62 & 23.53\\
 & TaylorSeer & 29.95 & 10.06 & 59.72 & 13.73 & 32.54 & 9.84 & 62.67 & 20.26\\
 & TeaCache & 36.76 & 10.35 & 67.79 & 21.57 & 40.11 & 10.34 & 69.65 & 22.88\\
 & L$^2$P & 40.44 & 10.41 & 66.68 & 18.95 & 39.91 & 10.56 & 68.99 & 19.61\\
 & \textbf{Ours} & \textbf{45.03} & \textbf{10.70} & \textbf{71.50} & \textbf{22.22} & \textbf{44.92} & \textbf{10.71} & \textbf{73.04} & \textbf{24.84}\\
\midrule
\blocktitle{Qwen-Image}{OneIG} & Native & 58.69 & 10.84 & 82.44 & 27.89 & 56.82 & 10.94 & 81.45 & 27.14\\
 & TaylorSeer & 36.00 & 9.68 & 70.10 & 20.35 & 40.53 & 9.66 & 73.60 & 22.36\\
 & TeaCache & 41.57 & 9.85 & 73.32 & 19.10 & 47.21 & 10.04 & 75.97 & 24.12\\
 & L$^2$P & 43.75 & 10.01 & 76.24 & 20.35 & 48.61 & 10.33 & 77.36 & 20.85\\
 & \textbf{Ours} & \textbf{50.53} & \textbf{10.36} & \textbf{80.25} & \textbf{25.13} & \textbf{52.79} & \textbf{10.41} & \textbf{80.71} & \textbf{26.38}\\
\midrule
\blocktitle{Qwen-Image}{LongText} & Native & 55.78 & 11.19 & 82.75 & 15.94 & 57.70 & 11.28 & 82.67 & 16.88\\
 & TaylorSeer & 35.45 & 10.26 & 72.46 & 7.50 & 43.45 & 10.23 & 76.62 & 10.31\\
 & TeaCache & 44.04 & 10.56 & 76.18 & 9.06 & 46.92 & 10.69 & 78.57 & 14.69\\
 & L$^2$P & 44.21 & 10.44 & 76.50 & 9.69 & 46.46 & 10.80 & 78.74 & 11.25\\
 & \textbf{Ours} & \textbf{49.20} & \textbf{10.96} & \textbf{81.08} & \textbf{16.88} & \textbf{52.70} & \textbf{10.97} & \textbf{81.06} & \textbf{15.00}\\
\bottomrule\end{tabular*}\endgroup
\end{table*}

\subsection{Experimental setup}
\paragraph{Model and benchmarks.}
We test Qwen-Image~\citep{qwen} on 30- and 50-step grids with 400 English and Chinese OneIG prompts~\citep{oneig}, 198 Qwen-Image-Bench text prompts (P198)~\citep{bench} and 320 LongText prompts~\citep{xomni}. For each method in Table~\ref{tab:main}, we generate one image per prompt and grid, using the first repeat for LongText. This gives 1,836 images per method across six settings.

\paragraph{Sampling budget and baselines.}
Native evaluates the model at every step. DDC uses 11 evaluations on the 30-step grid and 12 on the 50-step grid, reductions of 63.33\% and 76.00\%. Each evaluation takes two transformer calls for Qwen-Image because of classifier-free guidance.

TaylorSeer and \lp{} match DDC's call count. TeaCache varies it by image. Per grid, \lp{} uses 24 full trajectories. DDC uses 24 full and 24 sparse trajectories, costing 984 evaluations at 30 steps and 1,488 at 50.

\paragraph{Rendering and preference.}
Q-Judger Text Rendering (QJ) assesses text accuracy, layout and font, among other criteria. Following Qwen-Image-Bench~\citep{bench}, we average valid subscores per image, including zeros, then average valid image scores separately for each method. HPSv3 measures visual preference~\citep{hps}.

\paragraph{Whole-image transcription.}
GPT-6.3 Astra sees only the image and transcribes all visible text in reading order, marking unreadable characters. We normalize the reference $y$ and transcript $z$ alike (Appendix~\ref{app:pair}). OCR F1 counts matching tokens regardless of order. The exact match rate (CR) requires identical strings, so extra lettering can invalidate a match. For token counts $n_y,n_z$ and overlap $m$ counting each token up to its smaller frequency, we report
\begin{align}
 \mathrm{F1}&=100\,\mathbb{E}\left[\frac{2m}{n_y+n_z}\right],\\
 \mathrm{CR}&=100\,\mathbb{E}\left[\mathbf{1}\{y=z\}\right].
\end{align}
We count nonspace characters for Chinese and whitespace-separated words for English. On P198 we use characters if the reference contains Han characters and words otherwise. We average over images, excluding empty references and scoring empty transcripts as zero.

Each grid has 398 eligible OneIG, 153 P198 and 320 LongText references, giving 1,742 prompt--grid pairs in total.

\subsection{Comparison with existing caches}
\label{sec:main}
DDC leads TaylorSeer, TeaCache and \lp{} on QJ, HPSv3, F1 and CR in all six settings (Table~\ref{tab:main}). Relative to the highest-CR cache in each setting, it gains 43 exact matches on the 30-step grid and 13 on the 50-step grid. OneIG and LongText on the 30-step grid account for 19 and 23 of these gains, respectively.

\paragraph{MeanCache on LongText.}
We separately evaluate MeanCache~\citep{meancache} on the 50-step grid. To match DDC's 24 transformer calls, we reconstruct a 12-anchor schedule using the published objective (Appendix~\ref{app:pair}). DDC matches 48 of 320 references versus 38 for MeanCache and scores 52.70 versus 45.07 on QJ. MeanCache scores slightly higher on HPSv3 (11.00 versus 10.97).

\subsection{Comparison with native low-step sampling}
\label{sec:native11}
Native-$k$ uses the model's own $k$-step Euler schedule. With the same budget, DDC selects 11 anchors on the 30-step grid or 12 on the 50-step grid.

\begingroup\setlength{\intextsep}{7pt}
\begin{table}[H]\centering\small
\caption{OCR scores at each budget, pooled over 871 eligible references per grid.}\label{tab:native11}
\setlength{\tabcolsep}{1.35pt}\renewcommand{\arraystretch}{1.09}
\begin{tabular*}{\linewidth}{@{\extracolsep{\fill}}lcrrrr@{}}\toprule
\multirow{2}{*}{Model} & \multirow{2}{*}{$k$} & \multicolumn{2}{c}{F1\metricup} & \multicolumn{2}{c}{CR (\%)\metricup}\\
\cmidrule(lr){3-4}\cmidrule(l){5-6}
 & & Native-$k$ & DDC & Native-$k$ & DDC\\\midrule
\multirow{2}{*}{\mc{Qwen-Image}} & 11 & 71.43 & \textbf{79.02} & 16.99 & \textbf{21.58}\\
 & 12 & 72.16 & \textbf{79.49} & 17.91 & \textbf{21.93}\\
\bottomrule\end{tabular*}
\end{table}\endgroup

DDC gains 40 exact matches at 11 evaluations and 35 at 12 (Table~\ref{tab:native11}).

\subsection{Retention of full-sampling matches}
\label{sec:retention}
We pair images by prompt, grid and seed. Selecting the highest-CR cache in each setting, with ties broken in Table~\ref{tab:main} order, gives 323 exact matches out of 1,742. DDC gives 379. The methods disagree on 218 cases, with 137 unique matches for DDC and 81 for the selected caches.

Of 399 full-sampling matches, DDC retains 317 and these caches retain 249. On the other 1,343 cases, DDC adds 62 matches and the caches add 74. Thus 68 more retained matches and 12 fewer new matches explain the net gain of 56.

Selecting by retention changes only 30-step OneIG. TaylorSeer and \lp{} both match 81 references, but \lp{} retains 69 versus 62 for TaylorSeer. The cache total rises from 249 to 256. DDC retains $79.45\%$ versus $64.16\%$, a gap of 15.29 percentage points.

\paragraph{Online latency.}
On one H800 PCIe GPU, DDC speeds up generation over full sampling by $2.65$--$2.67\times$ on the 30-step grid and $4.05$--$4.06\times$ on the 50-step grid. These ratios exclude calibration.

\section{Ablations}
\label{sec:ablation}
\subsection{Fitting the displacement or the endpoint}
\label{sec:correction}
Local-only fits the teacher's displacement. Endpoint (DDC) measures the target displacement from the recorded student state. We keep the direction, anchors and coefficient bounds fixed and vary only the starting point in the target.

\paragraph{At fixed student states.}
On each grid, we fit on 20 prompts from five scenes and test on four from the sixth. We keep the anchors selected on all 24 prompts. We sum squared errors over the held-out prompts and multi-step intervals before noise injection. The counts below cover six scenes on two grids.
\begin{center}\small
\begin{tabular*}{\linewidth}{@{\extracolsep{\fill}}lrr@{}}\toprule
Lower squared error & Local-only & Endpoint\\\midrule
Teacher displacement & \textbf{12} & 0\\
Student landing point & 0 & \textbf{12}\\\bottomrule
\end{tabular*}
\end{center}

At the same recorded states, Stepwise has lower velocity error than Endpoint in all 12 comparisons. Endpoint has lower landing error than Stepwise in every comparison. These tests isolate the fitted update. At inference each student instead visits states determined by its own earlier jumps.

\paragraph{Fixed correction strengths.}
Tables~\ref{tab:correction}--\ref{tab:noise-policy} use Qwen-Image on P198 with 12 evaluations on the 50-step grid. QJ, HPSv3 and OCR cover 197, 198 and 153 images, respectively. We compare fitted coefficients with the fixed values $s_k=0$ and $s_k=1$ using the same anchors, random draws and noise and time rules.

\begin{table}[H]\centering\small\renewcommand{\arraystretch}{1.19}
\caption{Fixed and fitted displacement corrections on Qwen-Image P198 with 12 evaluations. Bold marks column maxima, including ties at the displayed precision.}\label{tab:correction}
\begin{tabular*}{\linewidth}{@{\extracolsep{\fill}}lrrrr@{}}\toprule
Update & QJ & HPSv3 & F1 & CR (\%)\\\midrule
Reuse ($s_k=0$) & 41.79 & 10.65 & 71.64 & 22.22\\
Fixed $s_k=1$ & 43.19 & \textbf{10.71} & 71.27 & 22.88\\
\midrule
\textbf{Fitted (DDC)} & \textbf{44.92} & \textbf{10.71} & \textbf{73.04} & \textbf{24.84}\\
\bottomrule\end{tabular*}\end{table}

On this grid, Local-only and Stepwise both yield zero after clipping in every multi-step interval. They therefore produce the reuse update. Fitting from the student state gives 38 exact matches, compared with 34 for reuse and 35 for $s_k=1$.

\subsection{Anchor selection and the next model input}
\label{sec:components}
We use Qwen-Image P198 throughout this comparison. The schedule determines which teacher states serve as targets. The perturbation and time adjustment affect the state and velocity at the start of the next jump. We change one policy at a time, collect new student trajectories on the same 24 prompts and refit each interval. Inference uses the corresponding policy with 12 evaluations.

\begin{table}[H]\centering\small\renewcommand{\arraystretch}{1.23}
\caption{Anchor and input policies on Qwen-Image P198. We refit the displacement for each policy.}\label{tab:components}
\begin{tabular*}{\linewidth}{@{\extracolsep{\fill}}lrrrr@{}}\toprule
Variant & QJ & HPSv3 & F1 & CR (\%)\\\midrule
w/o Schedule & 41.07 & 10.55 & 69.67 & 24.18\\
w/o Noise & 39.70 & 10.59 & 70.50 & 18.95\\\midrule
\textbf{Ours} & \textbf{44.92} & \textbf{10.71} & \textbf{73.04} & \textbf{24.84}\\\bottomrule
\end{tabular*}\end{table}

\paragraph{Anchor selection.}
\textbf{w/o Schedule} replaces the selected anchors with a fixed schedule (N5W3). Both schedules start at steps 0, 1 and 2. N5W3 then evaluates every fifth step through step 47. The selected schedule puts more evaluations near the start, choosing steps 4, 6 and 9 where N5W3 chooses 7, 12 and 17.

At the same budget, selecting anchors raises QJ from 41.07 to 44.92 and F1 from 69.67 to 73.04 (Table~\ref{tab:components}). The exact count rises by one, from 37 to 38.

\paragraph{Student perturbations.}
\textbf{w/o Noise} removes both the perturbation and the next time adjustment during collection and inference. After refitting, QJ falls from 44.92 to 39.70 and exact matches fall from 38 to 29.

\subsection{Noise components and time adjustment}
\label{sec:policy}
We separate the two noise terms from the time adjustment. All five policies use the selected anchors. We record trajectories and refit the coefficients separately for each policy. The first and last rows in Table~\ref{tab:noise-policy} repeat the corresponding controls from Table~\ref{tab:components}.

\begin{table}[H]\centering\footnotesize\setlength{\tabcolsep}{1.25pt}\renewcommand{\arraystretch}{1.25}
\caption{Noise policies on Qwen-Image P198. Global and Text are the coefficients in Eq.~\eqref{eq:noise}. Shift adjusts the time input (Eq.~\eqref{eq:lift}). Bold includes ties at two decimal places.}\label{tab:noise-policy}
\begin{tabular*}{\linewidth}{@{\extracolsep{\fill}}lrrcrrrr@{}}\toprule
Policy & Global & Text & Shift & QJ & HPSv3 & F1 & CR (\%)\\\midrule
No noise & 0.00 & 0.00 & Off & 39.70 & 10.59 & 70.50 & 18.95\\
Text only & 0.00 & 0.30 & On & 40.23 & 10.63 & 71.39 & 20.26\\
Global only & 0.20 & 0.00 & On & 42.88 & 10.67 & \textbf{73.04} & 24.18\\
No time shift & 0.20 & 0.10 & Off & 41.63 & 10.61 & 72.32 & 20.26\\\midrule
\textbf{Ours} & 0.20 & 0.10 & On & \textbf{44.92} & \textbf{10.71} & \textbf{73.04} & \textbf{24.84}\\
\bottomrule\end{tabular*}\end{table}

\paragraph{Time adjustment.}
With both noise terms active, we evaluate the model on the perturbed state $x_k$ using either the native time $\sigma_k$ or the adjusted time $\widetilde{\sigma}_k$. The adjustment uses the magnitude of the perturbation at each jump. Adjusting the time input raises QJ from 41.63 to 44.92 and F1 from 72.32 to 73.04. The number of exact matches rises from 31 to 38.

\paragraph{Global and text-region noise.}
The text-only variant sets the coefficient of the masked term to 0.30. For 25 of the 198 prompts the mask is empty, so this variant adds no noise and uses the native time. Three of these prompts have text references and contribute to F1 and CR.

Global noise alone gives the strongest single-term result. Adding the text-region term raises QJ from 42.88 to 44.92. Exact matches rise from 37 to 38. Both F1 scores round to 73.04.

\section{Conclusion}
A cache can follow the teacher's motion closely while carrying a starting error into the next jump. DDC measures the displacement from a recorded student state to the next teacher endpoint. With two velocities fixing the correction direction, the starting error enters the fit through a single projection.

\paragraph{Text retention.}
Across the six Qwen-Image settings, DDC retains 317 of 399 full-sampling matches. Selecting the best of the three caches in Table~\ref{tab:main} by retention in each setting preserves 256. These are judgments from a single transcription model. Incidental lettering or a transcription error can change a whole-image match.

\paragraph{Scope.}
The held-out tests compare updates at common student states. The rendering results also depend on anchor selection, perturbations and the next model time. We therefore attribute the retention gain to the complete sampler. Our experiments cover one model and two grids.

\paragraph{Deployment.}
We calibrate once per grid. On LongText with the 30-step grid, DDC takes 7.28 seconds per image online, compared with 19.32 for full sampling and 7.23 for TaylorSeer. For 1,000 images on this grid, the estimated cost of collecting 24 pairs brings DDC to 7.92 seconds per image (Appendix~\ref{app:amortized}).

\nobalance
\section*{Impact Statement}
Faster generation makes it cheaper to try new layouts and to produce misleading signs. Designers should check every word. Dropping \emph{NO} from \emph{NO CLIMBING} removes the prohibition.
\section*{AI Disclosure Statement}
AI assistants helped develop and check code, analyze results, simulate reviews and edit the paper. GPT-6.3 Astra transcribed the images used for OCR evaluation. Q-Judger scored text rendering. We verified image hashes and recomputed scores from normalized strings and coefficients from stored inner products.
\begingroup\small
\bibliography{refs}
\bibliographystyle{icml2027}
\endgroup

\clearpage
\appendix
\onecolumn
\small
\setlength{\parskip}{2pt}
\setlength{\intextsep}{6pt}
\section{Transcription and evaluation protocol}
\label{app:pair}
\paragraph{Blind transcription.}
Given only the image, GPT-6.3 Astra transcribes all visible text in reading order, including incidental text, errors, repetitions, punctuation, case, digits and gibberish. The instruction rules out completion, correction and translation. Each unreadable character or run of unknown length becomes $\square$. We concatenate lines in reading order.

\paragraph{Normalization.}
We adapt the punctuation and whitespace rules of OneIG-Bench~\citep{oneig}. We apply Unicode NFKC and case folding to both strings, replace punctuation with spaces, collapse whitespace and trim the ends. We remove spaces between adjacent Han characters, retaining alphabetic word boundaries, symbols and $\square$. We exclude empty normalized references and score empty transcripts as zero. For OCR F1 on OneIG and LongText, the benchmark language determines tokenization. We remove spaces for character counts, tokenize both strings alike and count repeats.

\paragraph{Pairing and scoring.}
We set Astra to medium reasoning effort and use the first valid transcript for each image. For an eligible image let $F$ and $A$ indicate exact matches by full and accelerated sampling. We compute retention as $\sum FA/\sum F$, pooling counts across settings. A match with $F=0$ contributes to CR but not to retention.

\paragraph{Cache implementations.}
TaylorSeer and \lp{} refresh at $0,1,4,7,\ldots,28$ on the 30-step grid and $0,1,2,7,12,\ldots,47$ on the 50-step grid. TaylorSeer extrapolates transformer outputs in the step index for each guidance branch, using up to three recent outputs at 30 steps and two at 50. Our \lp{} implementation learns a linear combination of past velocities for each step, including earlier predictions. It uses the guided velocity on Qwen-Image.
TeaCache reuses the transformer trunk residual until the accumulated change estimate reaches a threshold of 0.46 on the 30-step grid or 0.51889 on the 50-step grid. It refreshes at the first and last steps.

\paragraph{MeanCache schedule.}
For LongText on the 50-step grid, we use the published MeanCache loss and path objective~\citep{meancache} with $\gamma=4$ and 250 calibration trajectories. We cap the gap between anchors at seven steps. The reconstructed schedule evaluates at steps $0,1,2,3,4,7,14,21,28,35,42,49$ (zero-based).

\paragraph{Timing and amortization.}\label{app:amortized}
We time ten matched $1024\times1024$ images per setting after three warm-ups on one H800 PCIe GPU (BF16, batch size one). We synchronize CUDA before generation and after decoding, including text encoding. For $N$ images we estimate the time per image as $t_{\rm DDC}+24(t_{\rm full}+t_{\rm DDC})/N$. This approximation excludes trace I/O, schedule search and fitting.

\section{Paired calibration and sampling details}
\label{app:grid}
\paragraph{Calibration and setup.}
Both grids use 24 synthetic prompts (six scenes, two languages, two lengths, seeds 962101000--962101023) for anchor selection and fitting. The prompts are disjoint from evaluation. We use H800 PCIe GPUs and PyTorch 2.3.1 for Qwen-Image.
For item ID $i$, seeds are $314158+i$ on P198 and $842000000+i$ on LongText. OneIG pairs share seeds across languages. Item seeds are fixed across grids. Q-Judger and HPSv3 use seed 42. We set no seed for Astra.

\subsection{Interval selection on full trajectories}
We normalize the two costs in Eq.~\eqref{eq:costs} separately by their sums along a reference schedule $A_0$, then average over calibration prompts to obtain $\bar d_{jk}$ and $\bar e_{jk}$. The reference schedule follows the TaylorSeer refresh indices above and ends at $T$. With $\tau=\bar e_{T-2,T}$ and $[z]_+=\max(z,0)$, we solve
\[
 \min_{A}\sum_{(j,k)\in A}\bar d_{jk}
 \quad\text{subject to}\quad R(A)\le R(A_0),\qquad
 R(A)=\sum_{(j,k)\in A}[\bar e_{jk}-\tau]_+^2 .
\]
The dynamic program keeps only nondominated pairs of cumulative cost and penalty at each index and evaluation count. We fix the resulting schedule for calibration and inference.

\paragraph{Search space.}
We count anchors from zero and exclude the terminal state $T$ from the evaluation budget. The 30-step grid begins with four consecutive anchors and the 50-step grid with three. Subsequent intervals span 2 to $\lfloor 2T/K\rfloor$ steps, with the last interval fixed to two steps. The final interval sets the tolerance $\tau$. All intervals contribute to $R(A)$. If no feasible path meets the penalty constraint, the search returns the path with the smallest penalty.

\subsection{Attention mask and local noise scale}
\label{sec:noise}
To construct the mask in Eq.~\eqref{eq:noise}, we extract quoted or explicitly labeled text spans from the prompt. We read attention at block 29 of Qwen-Image, indexing from zero. For each span $g$, we average attention from its text queries to the image keys over heads and tokens at anchor $j$. Let $P_g$ be the resulting probability vector over $L$ image tokens. At location $l$ we set
\begin{equation}
 M_l=\max_g\clip(LP_{g,l}-1,0,1).
\end{equation}
This mask emphasizes regions receiving more than uniform attention from a requested span.

\paragraph{Local RMS.}
For the displacement $\bar x_k-x_j$, we first average squared entries across channels at each token. We then take the square root of the mean of these token values weighted by $M_l$ to obtain $r_M$. If the prompt has no text span or the mask is empty, we set $r_M=0$. The time increment in Eq.~\eqref{eq:lift} uses the realized perturbation across all tokens and therefore accounts for mask area and rounding.

\par\medskip\noindent\textbf{Preprint v1.} Future versions will include experiments on adapting DDC to other models and further ablation studies.

\end{document}